\documentclass[10pt,twocolumn,letterpaper]{article}

\usepackage[pagenumbers]{wacv} 

\usepackage[accsupp]{axessibility}  
\usepackage[utf8]{inputenc}
\usepackage{amsmath}
\usepackage{amssymb}
\usepackage{booktabs}
\usepackage{multirow}
\usepackage{array}
\usepackage{microtype}
\usepackage{tikz}
\usetikzlibrary{arrows.meta,positioning,calc,fit,shapes.geometric}
\definecolor{wacvblue}{rgb}{0.21,0.49,0.74}
\usepackage[pagebackref,breaklinks,colorlinks,allcolors=wacvblue]{hyperref}

\newcommand{\method}{JEPA-Loc}

\def\wacvPaperID{1241} 
\def\confName{WACV}
\def\confYear{2027}

\title{Localizing Temporal Errors in AI-Generated Videos \\
via JEPA Predictive Inconsistency}
\author{
Zhaoyuan Zhang$^1$ \quad
Minshan Xie$^{1,}$\thanks{Corresponding author.} \quad
Tien-Tsin Wong$^2$\\
$^1$ Guangdong University of Technology, China
\quad
$^2$ Monash University, Australia \\
{\tt\small zhangzhaoyuan1@mails.gdut.edu.cn} \quad
{\tt\small msxie@gdut.edu.cn} \quad
{\tt\small tt.wong@monash.edu}
}

\begin{document}
\maketitle
\begin{abstract}
    Current video generation models produce various localized spatiotemporal defects, from low-level visual artifacts to high-level physically invalid motion. Existing evaluation metrics only measure global visual quality but fail to locate frame/segment-level errors, hindering fine-grained quality analysis and post-processing refinement. To resolve this gap, we define a binary temporal error localization task to identify localized generation flaws. We present JEPA-Loc, a lightweight reference-free framework utilizing V-JEPA/I-JEPA prediction surprises for temporal error localization. Instead of treating JEPA merely as a frozen encoder, we take its latent prediction discrepancies as core error cues and enhance them with multi-scale temporal aggregation and graph-based structural modeling for hierarchical fine-grained reasoning. Extensive experiments validate the effectiveness of our predictor-driven signals for temporal error localization. Our method establishes a robust lightweight baseline and provides practical insights for fine-grained quality assessment of synthetic videos.
\end{abstract}
    
\section{Introduction}
\label{sec:intro}
\begin{figure}
    \centering
    \includegraphics[width=.99\linewidth]{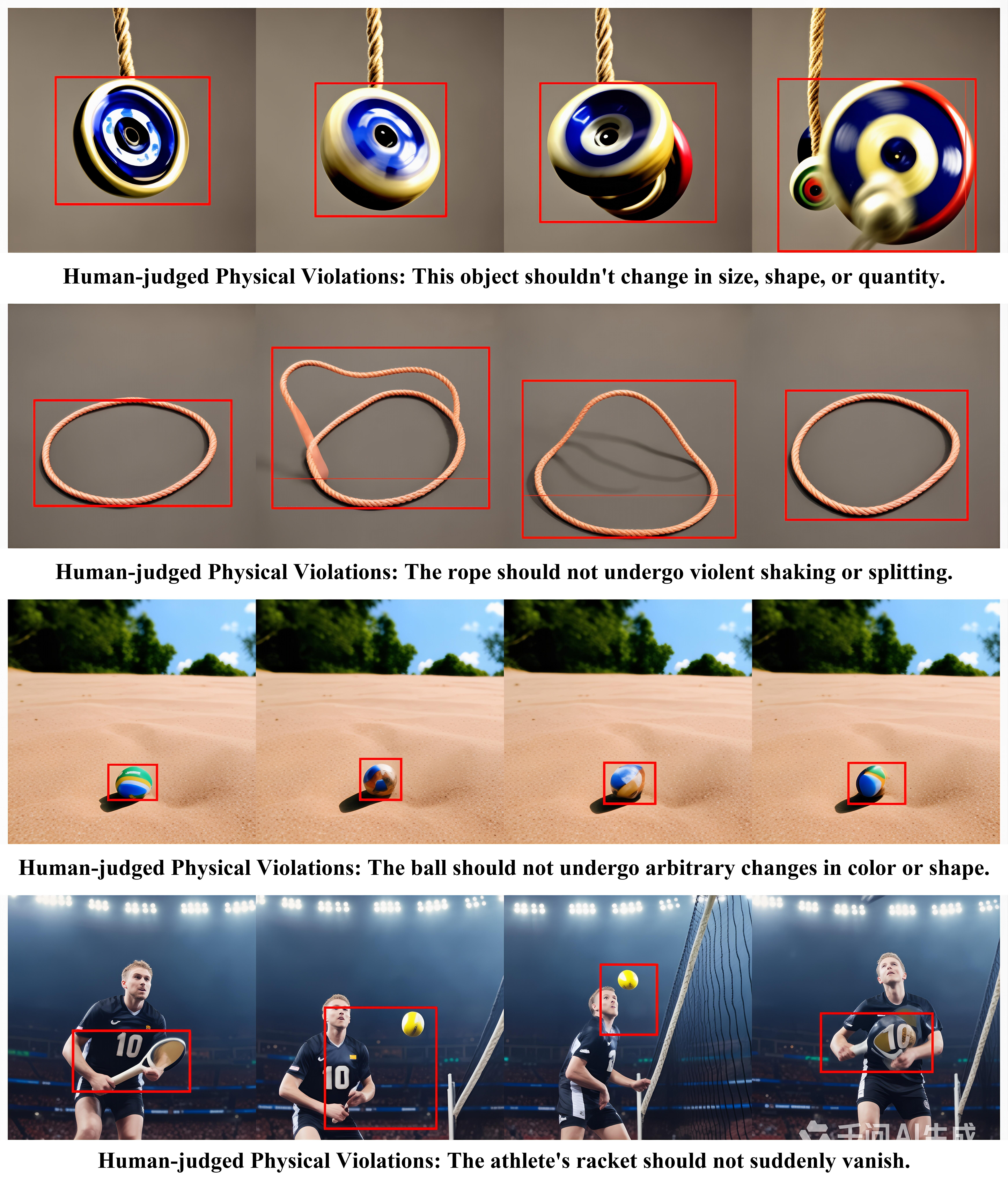}
    \vspace{-.1in}
    \caption{Typical generative video failures include inconsistent object identity, unphysical deformation, abrupt surface variation and broken temporal object persistence.}
    \vspace{-.15in}
    \label{fig:phyerror}
\end{figure}

Modern generative video models produce globally photorealistic content~\cite{gupta2024photorealistic,brooks2024video}, yet struggle with fine-grained temporal instability in long sequences, including frame inconsistency and persistent temporal drift~\cite{tu2026stream}. Even visually plausible videos frequently contain localized spatiotemporal defects, ranging from common artifacts
to physically implausible anomalies 
~\cite{cao2025temporal,tang2024hawk}. As shown in Fig.~\ref{fig:phyerror}, these subtle yet prevalent defects degrade visual quality and hinder practical deployment of generative video systems.
Existing video evaluation methods fail to capture such fine-grained temporal errors~\cite{vbench}. Prior efforts primarily focus on global quality scoring~\cite{bansal2025videophy}, text-video alignment~\cite{han2021fine}, deepfake discrimination~\cite{gu2021spatiotemporal,wang2026fvbench} and surveillance anomaly detection~\cite{eventvad}. They prioritize overall visual plausibility while ignoring sparse frame-level errors, limiting their capability for precise video refinement and granular quality inspection~\cite{ning2025video}. Additionally, standardized protocols for localized generative video error analysis remain scarce, making segment-level error localization a vital yet under-explored evaluation direction.

Self-supervised JEPA world models~\cite{ijepa,vjepa} learn robust spatiotemporal and physical priors from natural videos via latent future prediction, exhibiting inherent sensitivity to abnormal temporal variations. This makes JEPA a promising candidate for generative video error analysis. However, the standard causal prediction paradigm of JEPA is not directly applicable to error localization on synthetic videos. Conventional JEPA relies on reliable historical frames to predict future latent representations, whereas generated videos often contain pervasive ambiguous and corrupted frames, providing no trustworthy context for forward prediction.

To overcome this limitation, we identify a crucial property of JEPA's masked prediction scheme. Rather than depending on reliable historical contexts, JEPA predicts future latent features by following real-world spatiotemporal and physical priors. This yields a strong correlation between generation error severity and JEPA prediction residuals. Specifically, video segments with few artifacts maintain temporally consistent dynamics that align well with real-world priors, leading to minor feature mismatches between JEPA predictions and input latents. In contrast, segments contaminated by structural or physical anomalies break the learned temporal rules, yielding inconsistent prediction outputs and higher mismatch scores. This predictable variation allows us to exploit JEPA prediction residuals as reliable indicators for locating flawed segments in synthetic videos.

Guided by this insight, we propose \textbf{JEPA-Loc}, a lightweight, reference-free JEPA framework for fine-grained temporal error localization on generative videos. Unlike existing JEPA-based methods that rely on static encoder features, our approach quantifies generation errors by measuring latent prediction mismatch between JEPA's predicted representations and input video features. To stabilize score estimation against temporal noise and adapt to error segments of varying lengths, we adopt a multi-scale temporal scoring strategy to aggregate consistent mismatch signals across different segment granularities. Furthermore, we introduce topology-aware structural refinement to calibrate temporal segmentation and suppress unreasonable merging of error intervals. Integrating multi-scale residual measurement and structural topological modeling, our framework achieves robust segment-level localization of diverse temporal generation defects.

We conduct experiments on annotated generative video datasets. Empirical results confirm JEPA predictive residuals are effective temporal error indicators. 
Our main contributions are summarized below:
\begin{itemize}
    \item We formalize a binary temporal error localization task for synthetic videos, focusing on fine-grained faulty segment detection.
    \item We present JEPA-Loc, a reference-free JEPA-based pipeline that exploits masked latent prediction residuals as reliable evidence for fine-grained temporal generation errors in synthetic videos.
    \item We build a lightweight framework with multi-scale temporal aggregation and topology-aware refinement, effectively suppressing noise and capturing generation failures.
\end{itemize}

\section{Related Work}
\label{sec:related}

\noindent\textbf{Learned Video Quality Assessment. }
Video quality assessment is essential for monitoring and optimizing generative video models. Traditional methods exploit handcrafted low-level features to quantify compression artifacts and motion blur~\cite{zhang2018blind}, yet fail to handle complex distortions from modern generative models. Deep learning-based approaches have significantly advanced video quality evaluation~\cite{bansal2025videophy}. Most mainstream frameworks train dedicated networks to regress a single global perceptual score for full video clips. Beyond global regression, recent multimodal models support multi-dimensional perceptual evaluation~\cite{fu2025video}. Standard benchmarks including VBench~\cite{vbench}, EvalCrafter~\cite{evalcrafter} and FETV~\cite{fetv} evaluate visual fidelity, motion coherence, and text-video alignment, while new datasets such as AIGV-Assessor~\cite{aigvassessor}, T2VScore~\cite{t2vscore}, and VideoScore~\cite{videoscore} improve human correlation via large-scale multi-aspect human annotations. Further benchmarks including T2V-CompBench~\cite{t2vcompbench} and PhyGenBench~\cite{phygenbench} specialize in prompt adherence and physical plausibility evaluation for text-to-video generation.
Though effective for global ranking and multi-aspect benchmarking, existing methods adopt clip-level evaluation schemes. They prioritize holistic scoring and coarse attribute judgment rather than pinpointing isolated defective frames amid consistent sequences, lacking explicit temporal cues for artifact correction and model debugging. Our work addresses this limitation by shifting from global clip-level scoring to precise segment-level temporal error localization.

\vspace{.05in}
\noindent\textbf{Visual Anomaly Detection. }
Visual anomaly detection aims to identify data deviating from normal distributions and is extensively explored for video analysis. Early methods focus on surveillance footage to detect abnormal human behaviors and unexpected scene events. Weakly supervised video anomaly benchmarks learn segment-wise anomaly scores from clip-level labels~\cite{sultani2018realworld}, yet target real-world semantic incidents rather than subtle generative artifacts. Recent approaches integrate pre-trained language models and training-free pipelines to boost detection accuracy~\cite{eventvad,holmesvad}, but remain tailored for real-world semantic anomalies. In contrast, generative video defects correspond to subtle structural distortions and physical inconsistencies embedded within visually plausible frames~\cite{li2026skyra}, creating a key task discrepancy. Existing AI-generated media detectors including diffusion artifact classifiers~\cite{dire,divid} and multimodal deepfake benchmarks~\cite{wang2026fvbench} only perform full-clip synthetic classification without temporal localization. BrokenVideos~\cite{brokenvideos} conducts spatial artifact localization for generated videos but ignores temporal error diagnosis. Temporal action localization pipelines such as ActionFormer~\cite{actionformer} and TriDet~\cite{tridet} adopt segment-search architectures but target human action classification rather than generative fault detection. Weakly supervised temporal localization studies~\cite{pseudoformer,noco_wtal} analyze label noise and boundary ambiguity, yet their conclusions cannot generalize to generative video error analysis. Different from all prior work, our method focuses on binary segment-level localization of temporal artifacts specific to generative videos, unexplored in existing studies.

\vspace{.05in}
\noindent\textbf{World Models for Video Representation Learning. }
Self-supervised world models serve as powerful backbones for video tasks by modeling temporal dynamics and physical regularities. Masked visual modeling methods including MAE~\cite{mae2022} and VideoMAE~\cite{videomae} learn transferable representations via masked patch reconstruction. I-JEPA~\cite{ijepa} and V-JEPA~\cite{vjepa} adopt masked future prediction to learn robust hierarchical video embeddings. Current downstream applications primarily utilize pre-trained JEPA encoders to extract fixed semantic features for quality evaluation and classification, while discarding predictive residuals from predictor branches. In contrast, our method exploits JEPA prediction mismatches as direct error evidence, grounded on the intuition that local artifacts break consistency between predicted and observed latent embeddings. 
Additionally, segmentation-oriented mathematical models~\cite{potts_fast_partition,pcms_rof,fused_lasso_change} further support signal smoothing and sequence partitioning. However, our experiments verify that naive temporal regularization fails to accommodate the unique topological characteristics of generative video temporal errors, motivating our tailored JEPA-based localization framework. 

\section{Methodology}
\label{sec:method}

This work targets binary temporal error localization for synthetic videos. Unlike conventional video quality assessment requiring dense supervision for error categorization and severity estimation, our task aims at precise temporal segmentation of generation artifacts.
Given a synthetic video $V=\{x_t\}_{t=1}^{T}$, our framework outputs disjoint temporal segments $\mathcal{Y}$ covering all defective intervals.
\begin{equation}
    \mathcal{Y} = \{(s_i,e_i)\}_{i=1}^{N}, \quad 1 \le s_i \le e_i \le T
\end{equation}
where $s_i$, $e_i$ are start- and end-frame indices of the $i$-th error segment, and $N$ denotes the number of detected anomalous segments.
Our method is motivated by spatiotemporal priors within pre-trained JEPA world models. Natural videos obey consistent physical and temporal regularities, whereas synthetic videos often break these dynamics. Different from prior JEPA-based approaches that adopt static encoder features for global quality regression, we leverage masked latent prediction residuals as error-aware cues. Prediction mismatch correlates with defect severity. Normal segments produce small deviations, while error-prone regions yield strong residual responses. Inspired by this property, we design our JEPA-based framework for fine-grained temporal error localization on synthetic videos.

\begin{figure}[t]
  \centering
  \includegraphics[width=\linewidth]{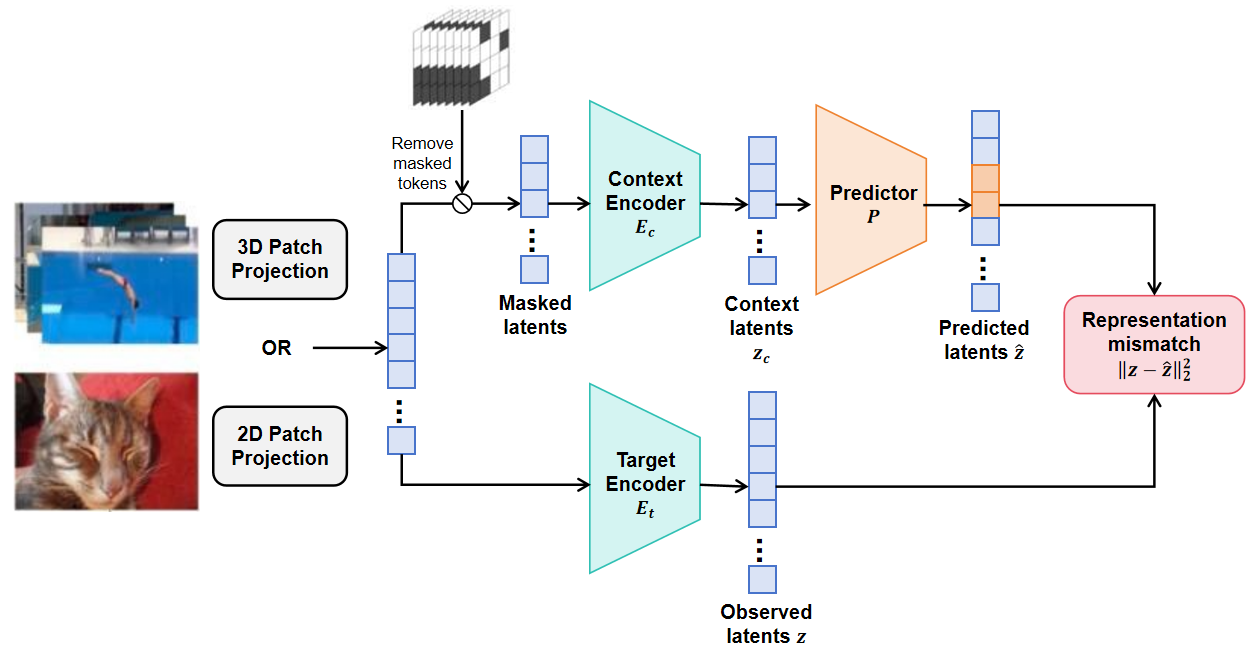}
  \vspace{-.1in}
  \caption{\textbf{JEPA predictive inconsistency principle.} The predictor maps visible context tokens and mask positions to target representations, compared against target-encoder outputs. \method{} uses this representation-space mismatch as temporal evidence. It does not reconstruct pixels or predict artifact categories.}
  \label{fig:jepa_principle}
\end{figure}

\begin{figure}[t]
  \centering
  \includegraphics[width=\linewidth]{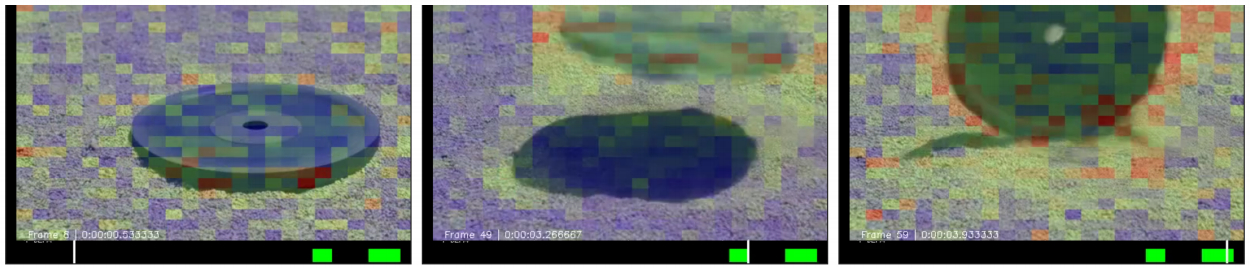}
  \small (a) early frame \quad\quad\quad  (b) mid frame \quad\quad\quad   (c) last frame \par\vspace{0.5em}
  \vspace{-.1in}
  \caption{\textbf{Qualitative JEPA detection-process visualization.} Panels show heatmap overlays and synchronized V-JEPA/I-JEPA temporal evidence. Green bars mark detected error windows and the white cursor marks the current frame.}
  \label{fig:jepa_detection_process_main}
\end{figure}

\begin{figure*}[t]
    \centering
    \includegraphics[width=.95\textwidth]{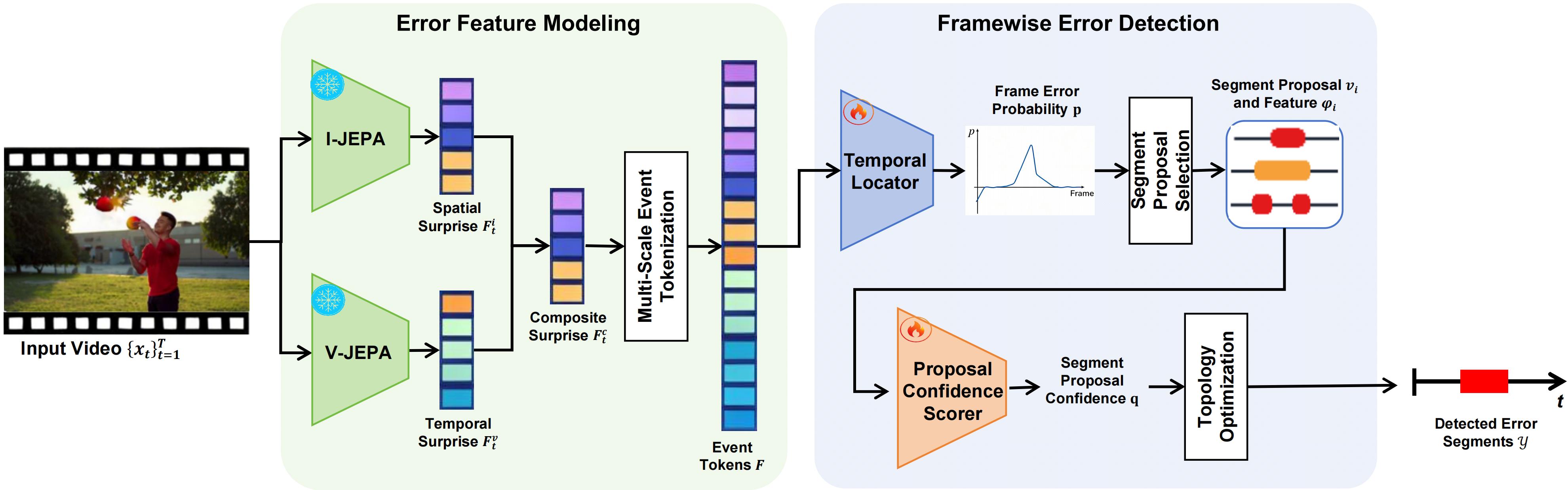}
    \caption{\textbf{Overview of \method{}.} Given a synthetic video input, we extract V-JEPA temporal and I-JEPA spatial surprise signals ($F_t^v$ and $F_t^i$), fused into a composite dual-JEPA representation $F_t^c$. Multi-scale temporal aggregation produces robust event tokens. The temporal locator predicts frame-level error probabilities $p$, from which segment proposal candidates $v_i$ are derived. A proposal confidence scorer is employed to generate confidence $q$ for each segment proposal $v_i$. Topology-aware graph constraints refine proposals by suppressing over-merging and separating disjoint error segments.}
    \vspace{-.1in}
    \label{fig:pipeline}
\end{figure*}

\subsection{Preliminary: JEPA World Model}
JEPA is a self-supervised world model learning spatiotemporal regularities from natural videos via masked latent prediction. Instead of memorizing static appearances, it predicts masked/future latents under physical constraints, making it sensitive to unnatural motion and structural anomalies in synthetic videos.
A standard JEPA contains three core components: a context encoder $\mathbf{E_c}$ for visible-content embedding, a target encoder $\mathbf{E_t}(\cdot)$ for latent extraction, and a lightweight predictor $\mathbf{P}(\cdot)$ for masked-state inference. During pre-training, partial tokens are masked, and the model infers masked latents from visible context. Given input $\mathbf{x}$ and masked variant $\mathbf{x_c}$, target encoder extracts ground-truth latents $\mathbf{z}$, and predictor generates predictions $\hat{\mathbf{z}}$ from $\mathbf{x_c}$ (Fig.~\ref{fig:jepa_principle}). Pre-training minimizes L2 prediction loss for consistent physical modeling:
\begin{equation}
    \mathbf{z}=E_t(\mathbf{x}),\qquad
    \hat{\mathbf{z}}=P\!\left(E_c(\mathbf{x}_c)\right), \qquad
    \mathcal{L}_{\text{JEPA}} = \Vert \mathbf{z} - \hat{\mathbf{z}} \Vert_2.
\end{equation}
We adopt two frozen JEPA variants for dual-domain modeling. I-JEPA captures static spatial defects, and V-JEPA models dynamic temporal inconsistency and inter-frame motion drift. At inference, prediction mismatch serves as a surprise signal quantifying video unnaturalness.

\subsection{Video Error Localization Framework}
Unlike existing JEPA-based video methods relying solely on frozen encoder features, our framework exploits predictor residuals to capture spatiotemporal inconsistencies between synthetic contents and real-world physical priors.
As illustrated in Fig.~\ref{fig:pipeline}, we build a lightweight two-stage localization pipeline on frozen I-JEPA and V-JEPA backbones. We first extract dual spatial and temporal surprise signals ($F_t^i$ and $F_t^v$) and aggregate multi-scale temporal statistics to form robust event tokens $F$ for noise suppression and pattern stabilization. The learnable temporal locator outputs dense frame-level error probabilities $p$. Segment proposals $v_i$ derived from frame responses are scored by a fold-trained confidence scorer to produce segment-level confidences $q$. Topology-aware graph constraints finally refine proposal boundaries to resolve over-merging and separate disjoint defective segments.

\vspace{.1in}
\noindent\textbf{Predictor Surprise Extraction.}
Most JEPA-based video metrics depend on clean reference contexts, which are inaccessible for artifact-prone synthetic videos without valid ground-truth supervision. We resolve this issue with a fully reference-free surprise extraction scheme rooted in JEPA's inherent physical priors.
Natural videos produce stable latent predictions with minor residuals, whereas synthetic structural distortions and unnatural motion violate real-world regularities and induce significant prediction mismatches. For each video window, we mask future tubelets and infer masked latents from valid context. The L2 distance between target and predicted latents serves as our error-aware surprise signal. We adopt dual-branch surprise estimation, where V-JEPA captures inter-frame motion inconsistency and I-JEPA identifies frame-level structural distortions.
\begin{equation}
    \begin{aligned}
    F_t^v &=
    \left\|
    E_t(\mathbf{x}_{t-k:t})
    -P\!\left(E_c(\mathbf{x}_{c,t-k:t})\right)
    \right\|_2,\\
    F_t^i &=
    \left\|
    E_t(\mathbf{x}_t)
    -P\!\left(E_c(\mathbf{x}_{c,t})\right)
    \right\|_2.
    \end{aligned}
\end{equation}
Here, $\mathbf{x_{t-k:t}=\{x_{t-k},\ldots,x_t\}}$ denotes the $(k+1)$-frame temporal context ending at frame $t$. $\mathbf{x_{c,t-k:t}=\mathcal{M}_v(x_{t-k:t})}$ is its V-JEPA masked view, and $\mathbf{x_{c,t}=\mathcal{M}_i(x_t)}$ is the masked I-JEPA image context.

To eliminate cross-branch magnitude gaps, spatial and temporal surprises are min-max normalized to $[0,1]$ and fused via weighted summation:
\begin{equation}
    \mathbf{F^c_t = \alpha \cdot \text{norm}(F^v_t) + (1-\alpha) \cdot \text{norm}(F^i_t)}
\end{equation}
where $\alpha$ is a hyperparameter balancing spatial-temporal modeling.

\vspace{.1in}
\noindent\textbf{Multi-Scale Event Tokenization.}
Raw frame-level surprise suffers from sporadic noise and unstable single-frame responses. To suppress trivial fluctuations and capture persistent error patterns, we propose multi-scale temporal event tokenization. Sliding windows $W=\{3,5,7\}$ adapt to both short fine-grained defects and long continuous anomalies, replacing noisy single-frame outputs with robust multi-scale statistics.
Multi-scale statistical features across all branches are concatenated into compact event tokens:
\begin{equation}
    \mathbf{F}_t =
    \operatorname{Concat}_{w\in W} \left[
    \operatorname{Stat}(F_t^v,w),
    \operatorname{Stat}(F_t^i,w),
    \operatorname{Stat}(F_t^c,w)
    \right].
\end{equation}
where $\text{Stat}(\cdot)$ aggregates window-wise mean and maximum values to retain global trends and peak anomaly responses. $\mathcal{H}(\cdot)$ denotes channel-wise concatenation. Resulting event tokens integrate multi-scale spatiotemporal anomaly information, filter transient noise, and provide discriminative features for downstream segmentation.

\vspace{.1in}
\noindent\textbf{Framewise Scoring and Segment Proposal Generation.}
Given robust multi-scale event tokens, we first perform frame-level anomaly estimation to generate dense and reliable temporal error responses. A lightweight dilated 1D TCN maps enhanced event tokens $\mathbf{F}$ to anomaly representations. Equipped with residual connections and multi-scale dilated convolutions, the TCN efficiently captures long-range temporal dependencies for video sequence modeling. Sigmoid activation transforms output features into frame-level error probabilities.
\begin{equation}
    \mathbf{p} = \sigma\big(\text{TCN}(\mathbf{F})\big)
\end{equation}
To mitigate extreme-value bias and boost temporal robustness, we fuse TCN outputs with rank-normalized V-JEPA priors. Residual signals are rank-mapped to $[0,1]$ for stabilized predictions:
\begin{equation}
    \mathbf{p}_{final} = \beta \cdot \mathbf{p} + (1-\beta) \cdot \text{rank}(F^v_t)
\end{equation}
where $\beta$ balances learnable TCN outputs and fixed JEPA priors.

Thresholding $\mathbf{p}_{final}$ yields a high-precision segment set $\mathcal{B}$. To cover potential ambiguous error regions and enrich candidate diversity, we generate a diversified segment proposal bank from multi-form JEPA temporal evidence. For each candidate segment, we extract structural descriptors $\boldsymbol{\phi}_i$ that encode temporal scale, internal response distribution and boundary contrast characteristics. These handcrafted features are fed into a fold-trained selector to produce segment-level confidence scores.
\begin{equation}
    q_i=f_{\theta}(\boldsymbol{\phi}_i)\in[0,1].
\end{equation}
During training, binary supervision is assigned based on temporal intersection-over-union ($\operatorname{tIoU}$) overlap between generated proposals and annotated ground-truth events, where proposals with $\operatorname{tIoU} \geq 0.3$ are treated as positive samples. 

\vspace{.1in}
\noindent\textbf{Temporal Localization with Graph Constraints.}
Although the generated segment proposals and corresponding confidence scores capture defective temporal intervals effectively, threshold-based proposal generation inevitably merges disjoint defective intervals separated by normal frames, which degrades temporal localization granularity. Instead of naive frame-level smoothing, we propose a topology-aware graph module to calibrate segment candidates at the set level. This module consists of graph construction, topology penalty regularization, and constrained optimization for precise temporal localization.

\textbf{(1) Graph construction.}
Each candidate segment is formulated as a graph node $v_i=(s_i,e_i,q_i)$ with temporal length $d_i=e_i-s_i+1$ and proposal confidence $q_i$.
Bidirectional support edges are built for segment pairs with $\operatorname{tIoU}(v_i,v_j)\ge\tau_s$, where each edge weight equals the corresponding tIoU value.
For nested segments satisfying $[s_j,e_j] \subset [s_i,e_i]$, directed containment edges $v_i \rightarrow v_j$ are added with weights computed as the duration ratio $d_j / d_i$. 

\textbf{(2) Topology penalty.}
Node confidence is updated via neighborhood aggregation and structural regularization.
\begin{equation}
    \begin{aligned}
    \tilde q_i={}&q_i+\lambda_s\underset{j\in\mathcal{N}_i}{\operatorname{mean}}q_j
    +\lambda_n\log(1+|\mathcal{N}_i|)\\
    &-\lambda_c[|\mathcal{C}_i|-1]_+
    -\lambda_b\max_{b\in\mathcal{B}}\operatorname{tIoU}(v_i,b).
    \end{aligned}
\end{equation}
Here $\mathcal{N}_i$ denotes overlapping neighboring segments, $\mathcal{C}_i$ represents nested child segments of $v_i$, and $[\cdot]_+$ is the positive truncation operator. $\mathcal{B}$ is the high-precision segment set derived from $\mathbf{p}_{final}$. 
$\underset{j\in\mathcal{N}_i}{\operatorname{mean}}q_j$ smooths noisy predictions via neighbor confidence aggregation. $\log(1+|\mathcal{N}_i|)$ enhances the reliability of segments with sufficient temporal connections. $[|\mathcal{C}_i|-1]_+$ inhibits over-merged segments containing multiple disjoint defects. $\max_{b\in\mathcal{B}}\operatorname{tIoU}(v_i,b)$ removes low-quality proposals redundant with precise base segments. All $\lambda$ coefficients are balancing hyperparameters and $\tau_s$ is the tIoU threshold for graph edge construction.

\textbf{(3) Optimization and decision.}
We solve for optimal non-overlapping segments by maximizing aggregated calibrated confidence $\tilde q_i$ with length penalty $d_i/T$ under exact pairwise-disjointness constraints.
\begin{equation}
    \begin{aligned}
    \mathcal{S}^{*}
    =&\arg\max_{\mathcal{S}\subseteq\mathcal{V}_q}
    \sum_{i\in\mathcal{S}}
    \left(\tilde q_i-\lambda_d d_i/T\right),\\
    &\text{s.t. }\operatorname{tIoU}(v_i,v_j)=0,
    \quad\forall i\neq j.
    \end{aligned}
\end{equation}
where $\mathcal{V}_q=\{i\mid \tilde q_i\geq\tau_q\}$ are candidates whose topology-adjusted scores exceed $\tau_q$. 
The remaining candidates are selected by exact weighted interval scheduling, which maximizes the total adjusted score while enforcing pairwise disjoint temporal intervals.

\section{Experiments}
\label{sec:experiments}

\begin{figure*}[t]
    \centering
    \includegraphics[width=\linewidth]{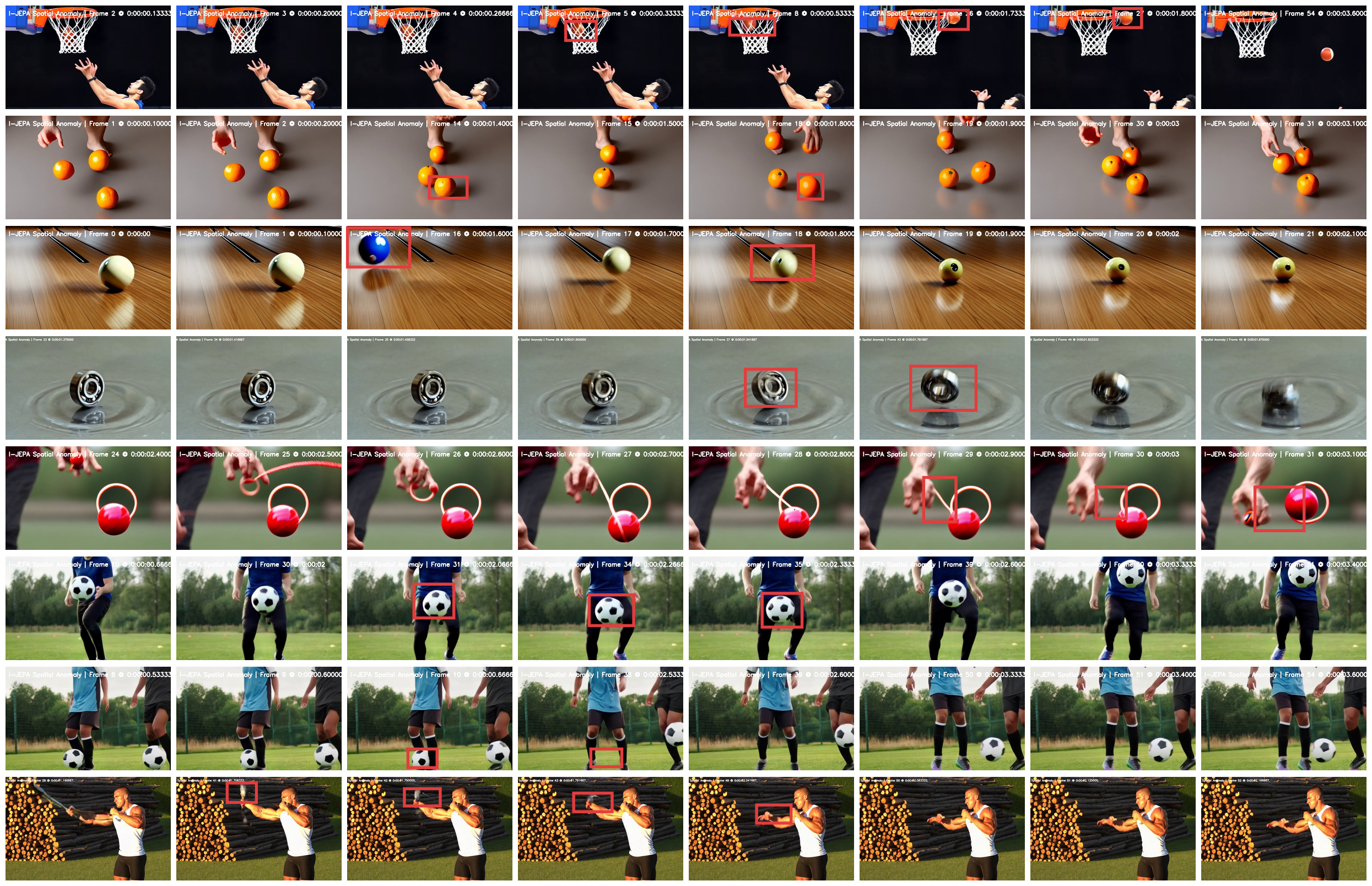}
    \vspace{-.2in}
    \caption{\textbf{Qualitative localization examples across representative generated-video artifacts.} Red boxes highlight visually defective regions in selected frames. The figure illustrates the kinds of localized artifacts targeted by the binary temporal localization protocol rather than claiming category-level classification.}
    \vspace{-.1in}
    \label{fig:main_result_qualitative}
\end{figure*}

\subsection{Experimental Setting}
\noindent\textbf{Dataset and Protocol. }
We build a custom annotated benchmark for temporal error localization of synthetic videos, enabling quantitative evaluation and ablation studies. The core Full215 dataset contains 215 video clips with 275 manually annotated error events. Splits are partitioned at the video level to eliminate data leakage. Although raw annotations include multiple error categories, we use binary labels for localization. 
We further curate the Clean79 subset for cross-domain diagnostic ablation, where only partial clip sources can be verified. An auxiliary JEPA-labeled dataset for mechanism analysis is kept outside training and evaluation. Full statistics and split details are provided in Table \ref{tab:dataset_protocol} and the supplementary material.

\noindent\textbf{Implementation Details. }
All experiments are implemented with PyTorch~\cite{pytorch2019} and run on a single NVIDIA RTX 5070Ti GPU. Pre-trained I-JEPA and V-JEPA models~\cite{ijepa,vjepa} are fully frozen during training to preserve learned spatiotemporal priors and stable predictive representations. Our framework is optimized with AdamW~\cite{adamw_loshchilov2019}, using a learning rate of $1\times10^{-4}$ and weight decay of $5\times10^{-4}$. All models are trained for 100 epochs with a batch size of 8, using a cosine annealing scheduler~\cite{sgdr_loshchilov2017} for adaptive learning rate adjustment.
We adopt binary cross-entropy (BCE) loss for frame-level anomaly supervision. Input videos are resized to $224\times224$ and sampled at 8\,fps.
For the topology-aware graph module, we set $\alpha=0.5$, $\beta=0.7$, $\tau_s=0.3$, $\lambda_s=0.2$, $\lambda_n=0.15$, $\lambda_c=0.4$, $\lambda_b=0.3$, $\lambda_d=0.2$, and $\tau_{\mathrm{nms}}=0.5$. The protected-update conditions enforce a total-duration ratio within $[0.75,1.0]$ and set-level IoU threshold of $0.75$.

\noindent\textbf{Evaluation Metrics. }
Following standard protocols for temporal error localization on synthetic videos, we adopt segment-level F1-score as the primary metric, with precision and recall as complementary measures. Unlike frame-level evaluation, which ignores the temporal integrity of erroneous events, segment-level evaluation assesses the alignment and completeness of predicted error intervals. During quantitative evaluation, predicted error segments are matched to ground-truth events via a standard overlap threshold strategy, ensuring fair and rigorous comparisons across baselines.

\begin{table}[t]
    \centering
    \caption{Dataset/protocol summary for data used in evaluation. 
    }
    \vspace{-.1in}
    \label{tab:dataset_protocol}
    \resizebox{\linewidth}{!}{
    \begin{tabular}{lccccc}
    \toprule
    Split & Clips & Frames & Pos. frames & Events & Role \\
    \midrule
    Full215 dataset & 215 & 23,567 & 18,041 & 275 & Training \\
    Clean79 anchor & 79 & 6,319 & 2,379 & 87 & Test \\
    \bottomrule
    \end{tabular}
    }
\end{table}

\subsection{Main Results}
We qualitatively evaluate our framework to intuitively validate its localization performance on synthetic video temporal errors. 
Since temporal error localization for generative videos is an emerging research task with no dedicated prior, we mainly present qualitative visualizations to demonstrate the localization capacity of our full pipeline. 
Fig.~\ref{fig:main_result_qualitative} shows our localization results on typical synthetic video defects, covering motion path anomalies, object vanishing, and abrupt object color variation. 
Leveraging JEPA's pre-learned spatiotemporal priors, our predictive residual signals sensitively capture subtle, imperceptible generation errors that challenge conventional feature-based methods. 
Moreover, the topological constraint effectively regularizes temporal segmentation and avoids unreasonable merging of discontinuous error intervals. 
These visual observations further verify the efficacy of our tailored framework for fine-grained temporal error localization on synthetic videos.

\subsection{Ablation Study}
We conduct comprehensive ablation experiments to quantify the contribution of each core component and identify the key performance bottleneck of temporal video error localization. We systematically investigate three critical factors: predictor-based error representation, temporal backbone architectures, and topology-aware structural refinement.

\vspace{.1in}
\noindent\textbf{Predictor Surprise Representation. }
We validate the effectiveness of our JEPA-predictor surprise representation for generative-video error localization~\cite{tang2024hawk,eventvad}. Table~\ref{tab:proxy} compares two JEPA-derived error modeling paradigms. The encoder-proxy baseline computes frame-wise cosine similarity over frozen JEPA encoder latents, treating large feature discrepancies as error cues. Relying only on appearance consistency, this static scheme ignores JEPA's spatiotemporal prediction and cannot capture physical-temporal violations, yielding poor discriminability against implicit generation errors with an F1 of 0.418. By contrast, our V/I-JEPA predictor surprise leverages JEPA's masked prediction: it measures errors via residuals between predicted and target latents under masking, directly quantifying violations of natural spatiotemporal priors. This dynamic modeling yields a large F1 gain of $+0.4028$ ($0.8208$ vs. $0.418$). The result confirms that predictor-derived residual surprise, instead of naive encoder-feature similarity, forms reliable evidence for temporal generation-error localization.

\begin{figure*}
    \centering
    \begin{minipage}[b]{.12\linewidth}
        \small
        (a) Encoder Proxy \\
        (b) Temporal Only\\
        (c) Spatial Only\\
        (d) Dual JEPA raw\\
        (e) Final JEPA-Loc \\
        (f) Ground-truth\\
    \end{minipage}
    \includegraphics[width=.85\linewidth]{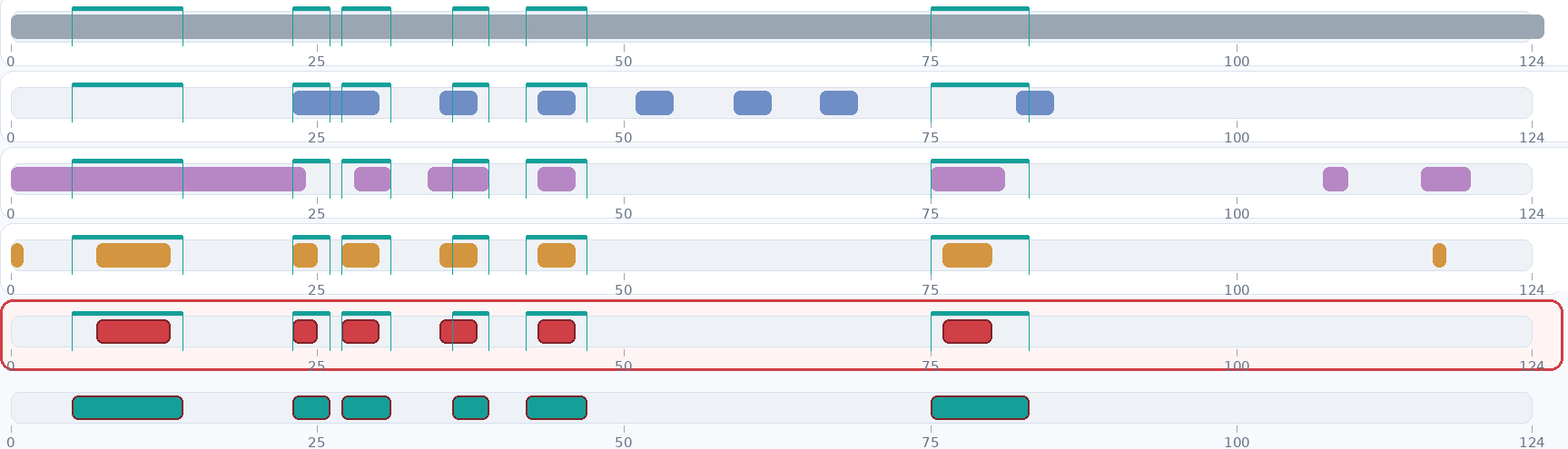}
    \\
    \begin{minipage}[b]{.12\linewidth}
        \small
        \textbf{Composite JEPA} \\
        \\
    \end{minipage}
    \includegraphics[width=.85\linewidth]{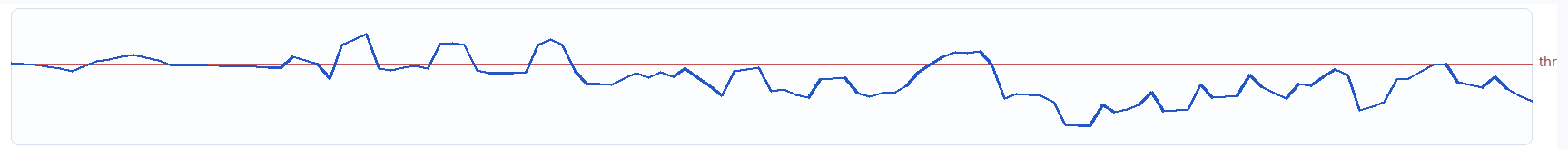}
    \vspace{-.1in}
    \caption{\textbf{Ablation studies.} The encoder-proxy baseline suffers severe over-merging, while single-branch and naive dual-branch methods produce fragmented predictions. Full JEPA-Loc suppresses spurious signals and yields compact windows aligned with ground-truth errors, validating dual JEPA cues and segment stabilization.}
    \label{fig:ablation}
\end{figure*}

\begin{figure*}
    \centering
    \includegraphics[width=.95\linewidth]{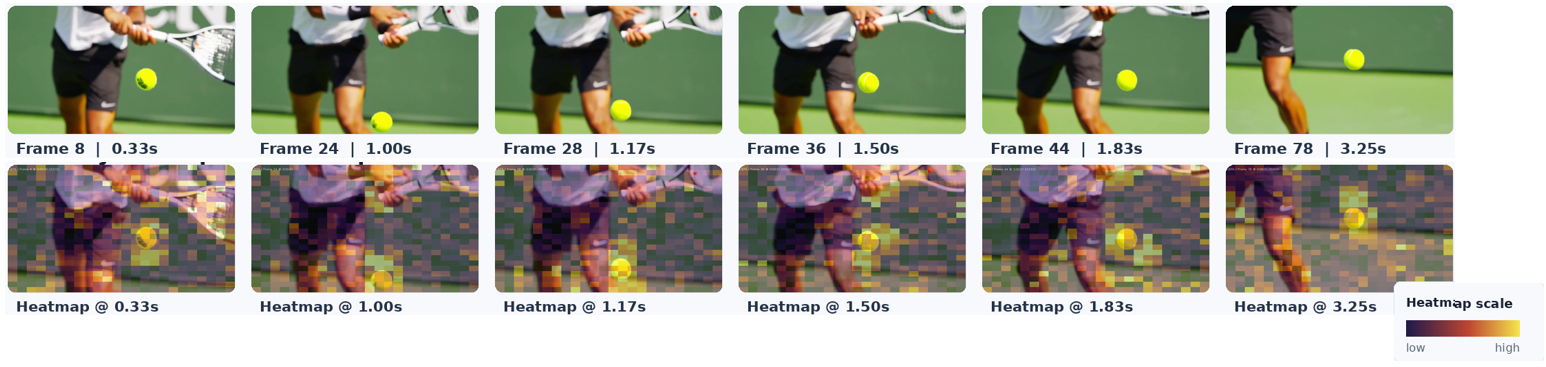}
    \vspace{-.15in}
    \caption{\textbf{JEPA surprise signals visualization.} The second row shows the visualized heatmap of JEPA surprise signals. }
    \label{fig:heatmap}
\end{figure*}

Qualitative visualization in Fig.~\ref{fig:ablation} further supports our quantitative conclusions. The encoder-proxy baseline suffers from severe segment over-merging, while single-branch and naive dual-branch designs yield fragmented and unstable predictions. Leveraging robust JEPA surprise representations and graph-based topological constraints, our full framework suppresses spurious prediction responses and produces compact, precise error boundaries aligned with ground-truth annotations. We also visualize our globally normalized JEPA surprise signals in Fig.~\ref{fig:heatmap}. The tennis ball falls with unnatural upward motion, and our JEPA surprise signals show a strong response to this erroneous motion.

\begin{table}[t]
    \centering
    \caption{True predictor signals contribute $+$0.4028 absolute F1 over encoder-proxy approximations.}
    \vspace{-.1in}
    \label{tab:proxy}
    \resizebox{\linewidth}{!}{
    \begin{tabular}{lcc}
    \toprule
    Signal source & F1 & Notes \\
    \midrule
    Encoder proxy & 0.418 & cosine distance \\
    \textbf{True V/I-JEPA predictor (Ours)} & \textbf{0.8208} & offline surprise \\
    \bottomrule
    \end{tabular}
    }
\end{table}

\vspace{.1in}
\noindent\textbf{Temporal Backbone Architectures. }
We first ablate classic temporal backbones, including BiLSTM~\cite{bilstm_graves2005} and TriDet-lite~\cite{tridet}, to investigate the limits of conventional temporal modeling. As shown in Table~\ref{tab:ablations}, these purely temporal architectures yield saturated performance with F1 scores below 0.81 and minor architectural differences. This indicates that standard temporal feature learning suffers inherent bottlenecks in fine-grained generation error localization, and backbone redesign alone cannot deliver further gains.

We further compare JEPA-Loc against dominant video understanding baselines, including ActionFormer~\cite{actionformer} (a strong Temporal Action Localization, TAL model) and VideoMAE~\cite{videomae} (a prevalent self-supervised backbone for Video Anomaly Detection, VAD). The baselines are adapted to binary localization and share video-level splits, one-to-one segment matching, and a temporal IoU threshold of 0.3. Table~\ref{tab:external_baselines} reports higher segment-level F1 for JEPA-Loc than for the compared external baselines on Full215. The smaller improvement over the JEPA-based temporal comparators in Table~\ref{tab:main} suggests a more modest incremental benefit from the complete pipeline. These comparisons support the use of predictive residuals for the evaluated task.

\begin{table}[t]
\centering
    \caption{Main 5-fold results. The main table reports deployable or strict out-of-fold methods.
    }
    \vspace{-.1in}
    \label{tab:main}
    \resizebox{.95\linewidth}{!}{
    \begin{tabular}{lccc}
    \toprule
    Method & F1 & P & R \\
    \midrule
    h32 hybrid + hysteresis & 0.8028 & 0.9011 & 0.7253 \\
    Strict BiLSTM + JEPA rank & 0.8083 & 0.9093 & 0.7288 \\
    JEPA-TriDet-lite & 0.8031 & 0.9081 & 0.7220 \\
    \textbf{Our JEPA-Loc} & \textbf{0.8208$\pm$0.0374} & \textbf{0.9084} & \textbf{0.7490} \\
    \bottomrule
    \end{tabular}
    }
\end{table}

\begin{table}[t]
    \centering
    \caption{External VAD/TAL baselines on Full215 dataset.}
    \vspace{-.1in}
    \label{tab:external_baselines}
    \resizebox{.9\linewidth}{!}{
    \begin{tabular}{lccc}
    \toprule
    Method & F1 & P & R \\
    \midrule
    Frozen R3D-18 VAD & 0.6060 & 0.5783 & 0.6384 \\
    R3D TriDet-style adapter & 0.6935 & 0.7514 & 0.6612 \\
    R3D ActionFormer-style adapter & 0.7652 & 0.8524 & 0.6949 \\
    Official ActionFormer (R3D) & 0.7758 & 0.8836 & 0.6936 \\
    VideoMAE + ActionFormer-style & 0.7630 & 0.8919 & 0.6708 \\
    \textbf{JEPA-Loc} & \textbf{0.8208} & \textbf{0.9084} & \textbf{0.7490} \\
    \bottomrule
    \end{tabular}}
\end{table}

\vspace{.1in}
\noindent\textbf{Topology-Aware Graph Constraints. }
We ablate different topology-aware refinement designs in Table~\ref{tab:ablations} to quantify their effects on balancing precision and recall. All topological variants surpass vanilla temporal baselines, confirming that structural calibration effectively mitigates segment over-merging in naive segmentation.
Two coherence-based topology variants deliver distinct trade-off characteristics. The aggressive small setting boosts recall to 0.7557 but reduces precision to 0.8872 due to over-splitting. The conservative strict variant preserves higher precision at the expense of slightly lower recall. Further upgrading to set-level topology matching protected optimization improves overall F1 by recovering fine-grained error events from over-merged coarse segments, achieving better recall than coherence-only strategies.
Our final design adaptively integrates the above topological behaviors. It retains high-precision base predictions and enables recall-oriented splitting only under strict structural constraints. This strategy achieves the best F1 score of 0.8208 with well-balanced precision and recall, demonstrating that adaptive topology-aware set selection is critical for reliable fine-grained temporal localization.

\begin{table}[t]
    \centering
    \caption{Representative ablations and external temporal-localization baseline.}
    \vspace{-.1in}
    \label{tab:ablations}
    \resizebox{.85\linewidth}{!}{
    \begin{tabular}{lccc}
    \toprule
    Configuration & F1 & P & R \\
    \midrule
    JEPA-TriDet-lite & 0.8031 & 0.9081 & 0.7220 \\
    Strict BiLSTM + JEPA rank & 0.8083 & 0.9093 & 0.7288 \\
    Topology replacement protected & 0.8151 & 0.9107 & 0.7386 \\
    Coherence topology, small & 0.8158 & 0.8872 & 0.7557 \\
    Coherence topology, strict & 0.8143 & 0.8929 & 0.7490 \\
    Topology matching protected & 0.8203 & 0.8979 & 0.7562 \\
    \textbf{Our JEPA-Loc} & \textbf{0.8208} & \textbf{0.9084} & \textbf{0.7490} \\
    \bottomrule
    \end{tabular}
    }
\end{table}

\subsection{Limitations}
\begin{figure}[t]
  \centering
  \includegraphics[width=.32\linewidth]{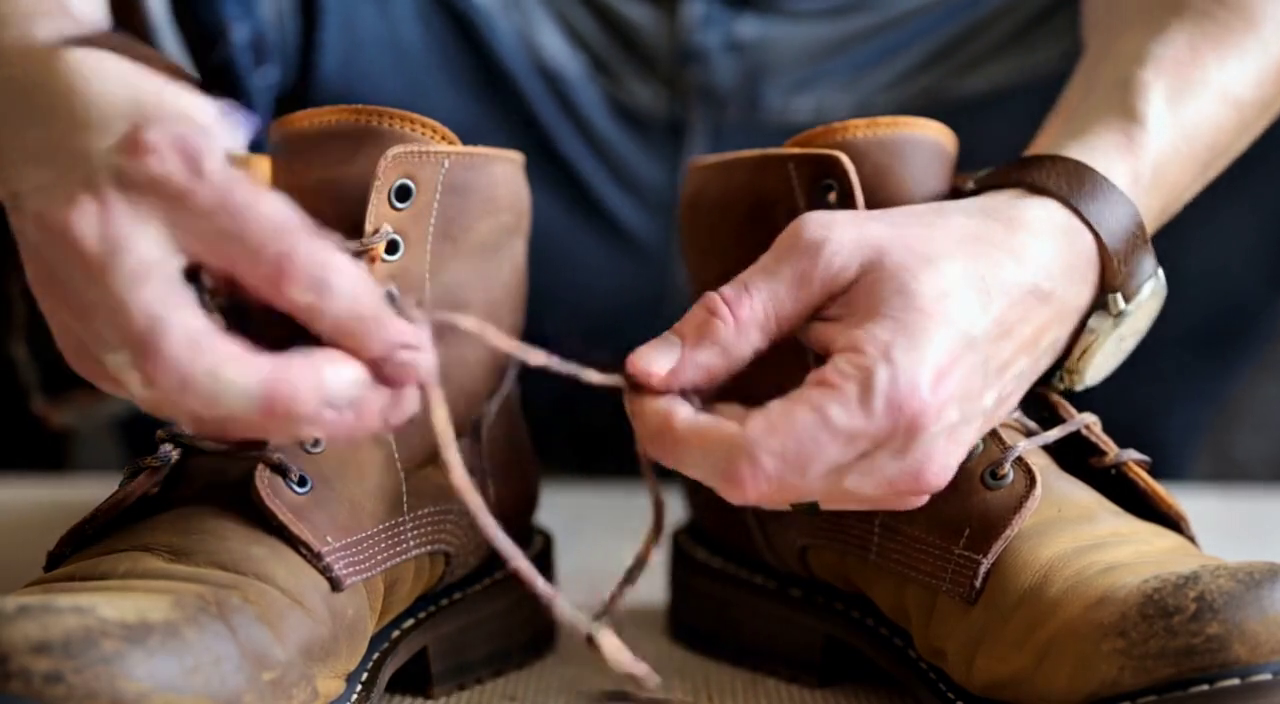}
  \includegraphics[width=.32\linewidth]{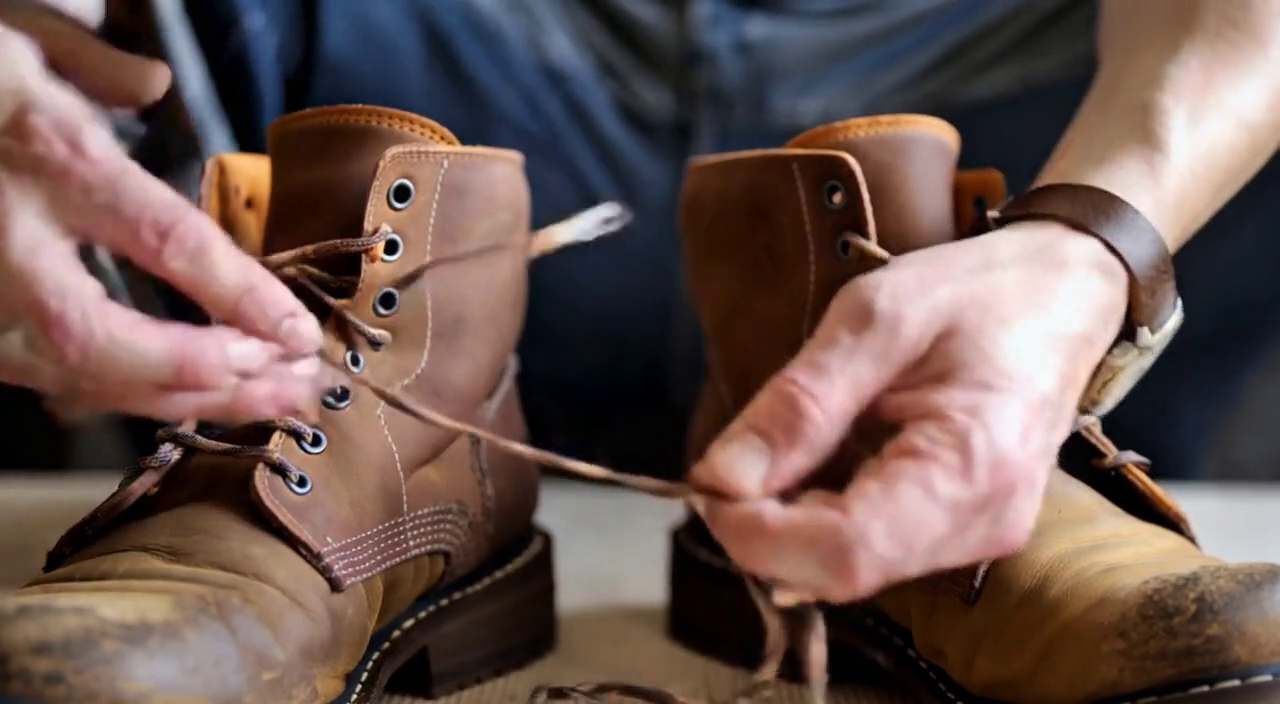}
  \includegraphics[width=.32\linewidth]{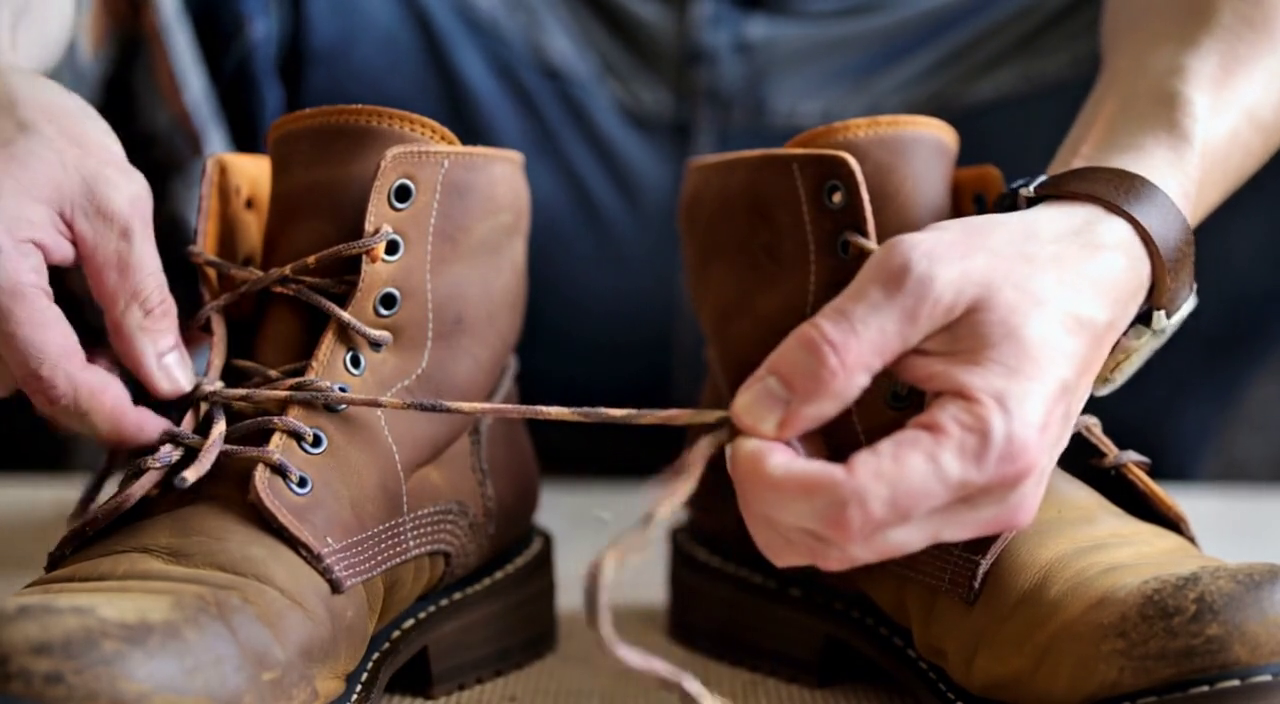}\\
  \includegraphics[width=.32\linewidth]{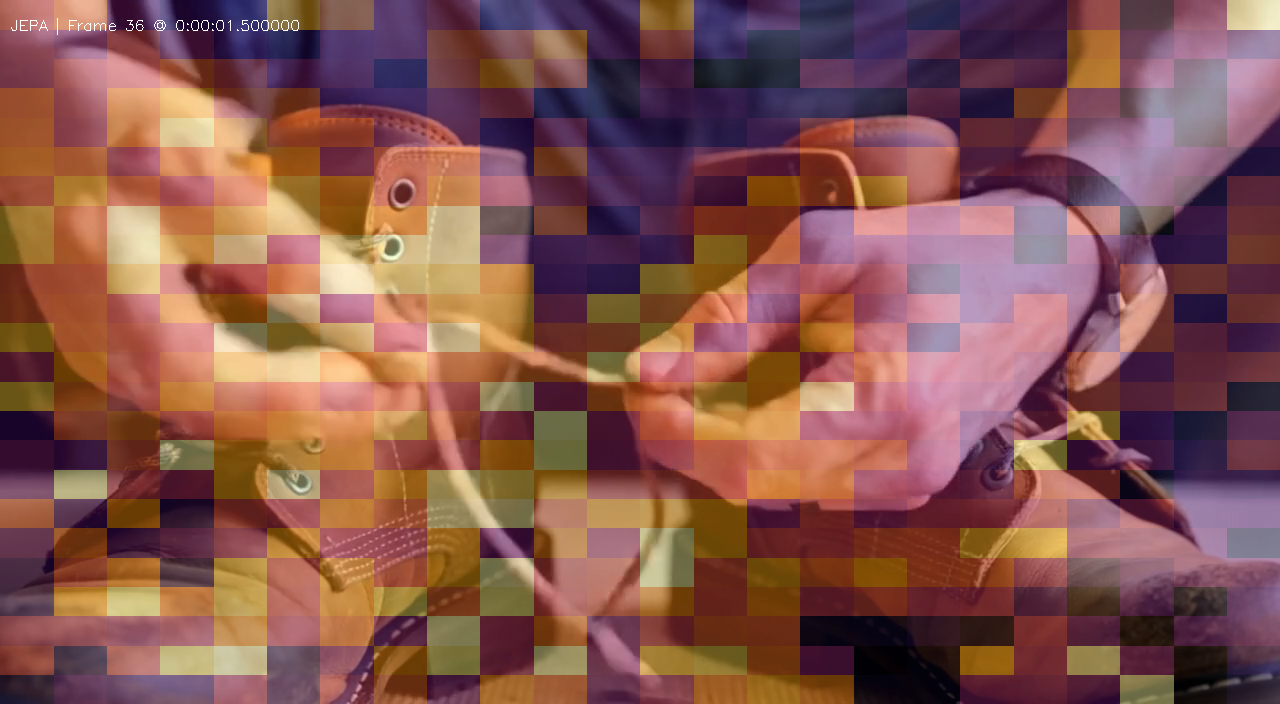}
  \includegraphics[width=.32\linewidth]{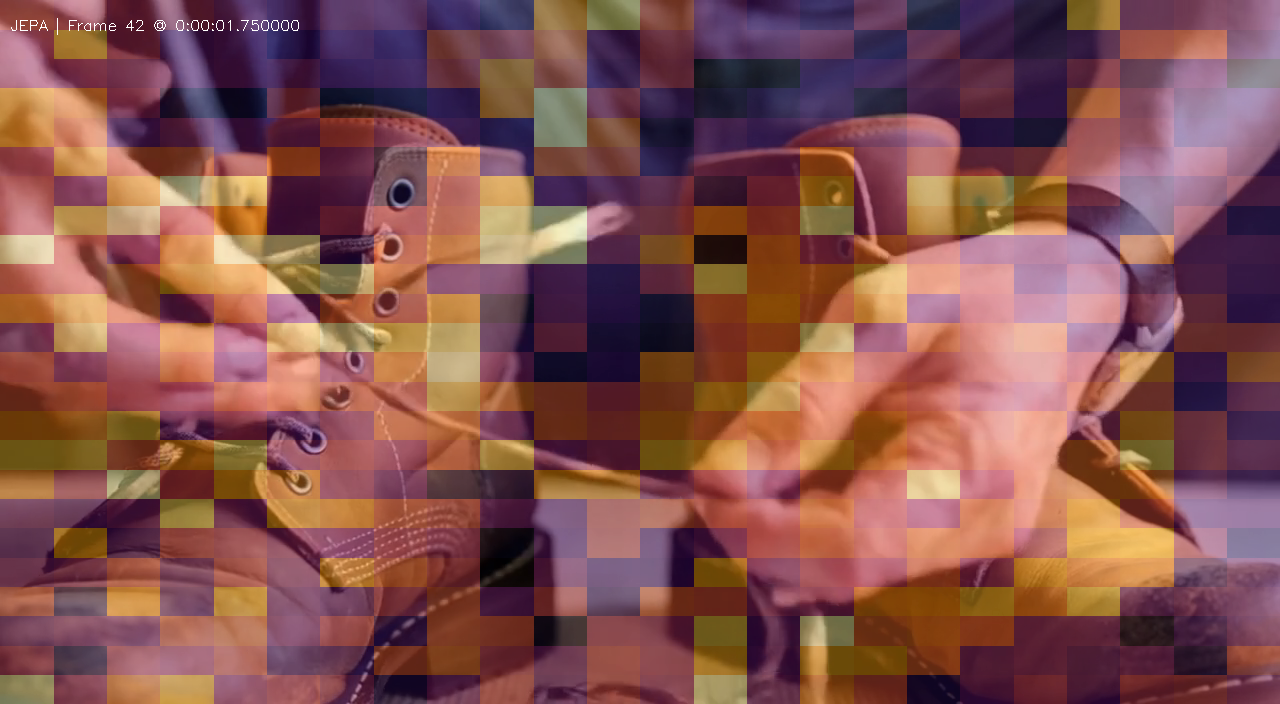}
  \includegraphics[width=.32\linewidth]{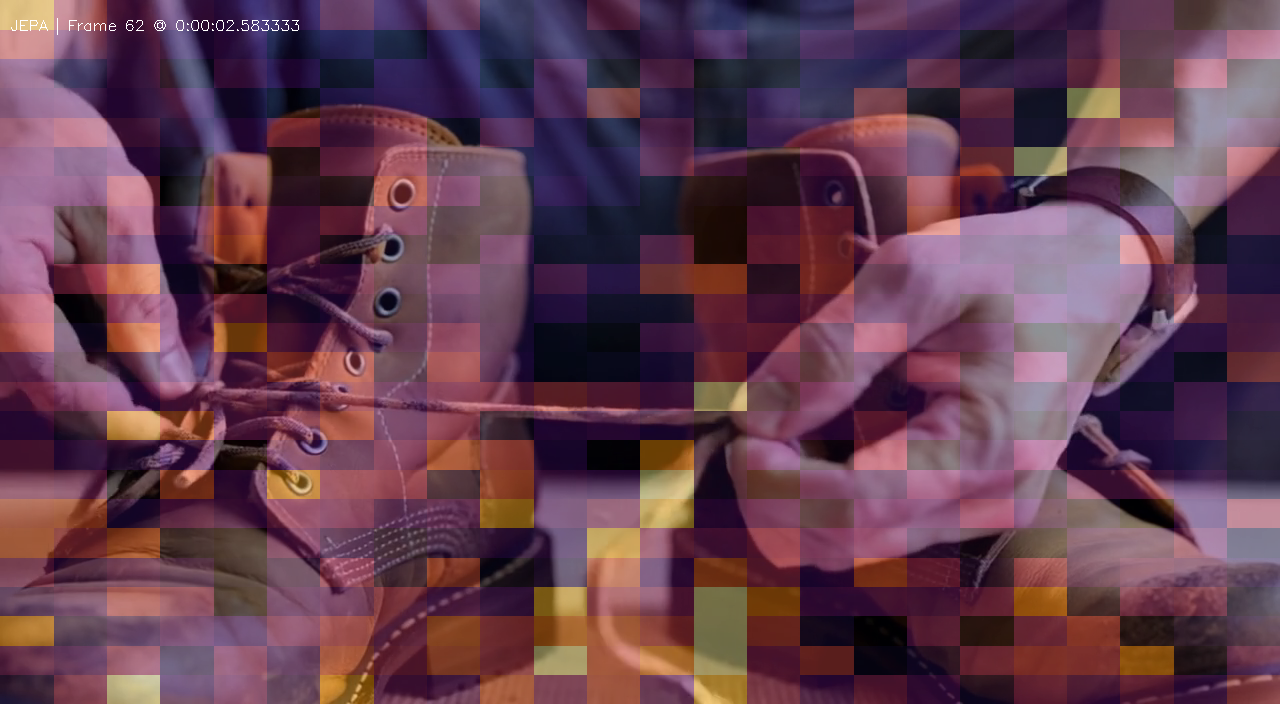}
    \vspace{-.1in}
  \caption{\textbf{Limitations.} The model falsely responds to natural irregular hand motions and misses subtle defects like deformed shoelaces, due to limited fine-grained discrimination of JEPA priors.}
  \label{fig:limitation}
\end{figure}

Our method also suffers from some limitations. First, it only yields binary temporal segmentation results to locate defective video segments, without discriminating specific artifact types. Fine-grained error classification remains a future extension. Second, as shown in Fig.~\ref{fig:limitation}, the model may generate false positives on natural irregular motions and overlook subtle structural defects (e.g., tiny shoelace deformation). This is because JEPA focuses on salient temporal dynamics and lacks sensitivity to minor local structural anomalies. Future work will integrate multi-scale and category-aware modeling to address these limitations.

\section{Conclusion}
\label{sec:conclusion}

We propose \method{}, a two-stage JEPA-driven framework for fine-grained binary temporal error localization on AI-generated videos. Our method exploits prediction residuals from V-JEPA and I-JEPA to extract spatiotemporal inconsistency cues, which are aggregated into compact multi-scale event tokens and further calibrated via graph-based topological refinement. Our approach achieves a segment-level F1-score of 0.8208 on the evaluated benchmark. Broader cross-generator generalization and the sensitivity of graph refinement parameters require further study.

{
    \small
    \bibliographystyle{ieeenat_fullname}
    \bibliography{references}
}

\end{document}